\documentclass{article}
\usepackage{spconf}
\usepackage{amsmath,amssymb}
\usepackage{booktabs}
\usepackage{multirow}
\usepackage{graphicx}
\usepackage{xcolor}
\usepackage{url}
\usepackage{cite}
\usepackage{hyperref}

\title{ReflexShield: Force-Estimated Action Blending for Compliant Humanoid Control}
\name{Cunwang Liu, Zhixiang Liu, Yujie Xiong, Zhiqi Li,
Peng Zhai\sthanks{Corresponding author},
Lihua Zhang\textsuperscript{*}}
\address{Fudan University\\
College of Intelligent Robotics and Advanced Manufacturing\\
Shanghai, China}

\begin{document}
\maketitle

\begin{abstract}
Unexpected contact alters the control requirements while the task objective
remains unchanged. Inspired by the human withdrawal reflex, we add a learned
safety layer to a locomotion policy while leaving the nominal policy frozen.
The layer estimates a seven-dimensional interaction signal from proprioceptive
history, predicts per-joint action-authority coefficients, and blends the
nominal action with a dynamically relaxed target. A torso-force channel
reduces lower-body action authority during suspension and restores nominal
control after release; independent hand-force channels produce directional arm
yielding aligned with the applied force. In the tested scenarios, simulation
and hardware experiments showed lower-body softening, recovery after release,
and arm displacement that increased with the commanded compliance level. These
results support adding protective compliance without fine-tuning the nominal
locomotion policy.
\end{abstract}

\begin{keywords}
Humanoid robots, compliant control, force estimation, action blending,
reinforcement learning
\end{keywords}

\section{Introduction}
When a person touches a hot surface, a withdrawal reflex can rapidly redirect
the limb before deliberative movement is completed. Humanoid policies face an
analogous deployment problem when contact changes without changing the intended
task, but conventional whole-body policies do not automatically provide such a
protective response. When a robot is lifted by a tether, lower-body targets may
remain active even after ground support is lost, while arm position references
can remain rigid under a strong external pull. Permanently relaxing the controller
is not a solution, because locomotion coordination and posture regulation must
be restored after the event.

Deep reinforcement learning has produced robust legged and humanoid motion
policies in simulation and on hardware
\cite{hwangbo2019learning,rudin2022learning,miki2022slr}. Motion-generation
methods study smooth humanoid trajectory transitions and reusable action
representations \cite{hu2026progressive,shi2026care}. Classical impedance and
operational-space control provide interpretable force--motion mappings
\cite{hogan1985impedance,khatib1987unified}, while safe reinforcement learning
constrains policy outputs with explicit barriers \cite{cheng2019safe}. Other
work addresses long-horizon memory, VLA- or diffusion-based manipulation,
activity progress, robust sensing, and policy-threat detection
\cite{zheng2026memory,huang2026boxchain,li2026manipdreamer,wang2026partcentric,
zoppellari2026multiview,deng2026radareye,sun2026malicious}. These methods
advance motion generation, semantic generalization, or monitoring, but leave
open the low-level question of how an existing whole-body policy can yield
locally under unexpected forces and recover its nominal behavior.

Inspired by the rapid, local response of neurophysiological withdrawal
reflexes, we propose ReflexShield, a safety layer around a frozen nominal
policy. It estimates interaction from proprioceptive history and predicts
per-joint action-authority coefficients $\alpha_j$ to blend the nominal action
with a dynamically relaxed target. A torso channel controls lower-body
relaxation, while independent left- and right-arm channels enable directional
yielding without unnecessarily changing the opposite arm. The auxiliary branch
thus adds transient protective compliance while the nominal policy retains
task-level coordination and remains available for recovery. Our contributions
are as follows:
\begin{itemize}
\item We propose ReflexShield, a force-estimated, per-joint safety layer for
transient compliance around a frozen locomotion policy.
\item We introduce body-part-local blending for lower-body suspension softening
and directional arm yielding.
\item We evaluate ReflexShield in simulation and on humanoid hardware, showing
suspension softening, nominal recovery, and directional arm yielding.
\end{itemize}

\begin{figure}[t]
\centering
\includegraphics[width=\columnwidth]{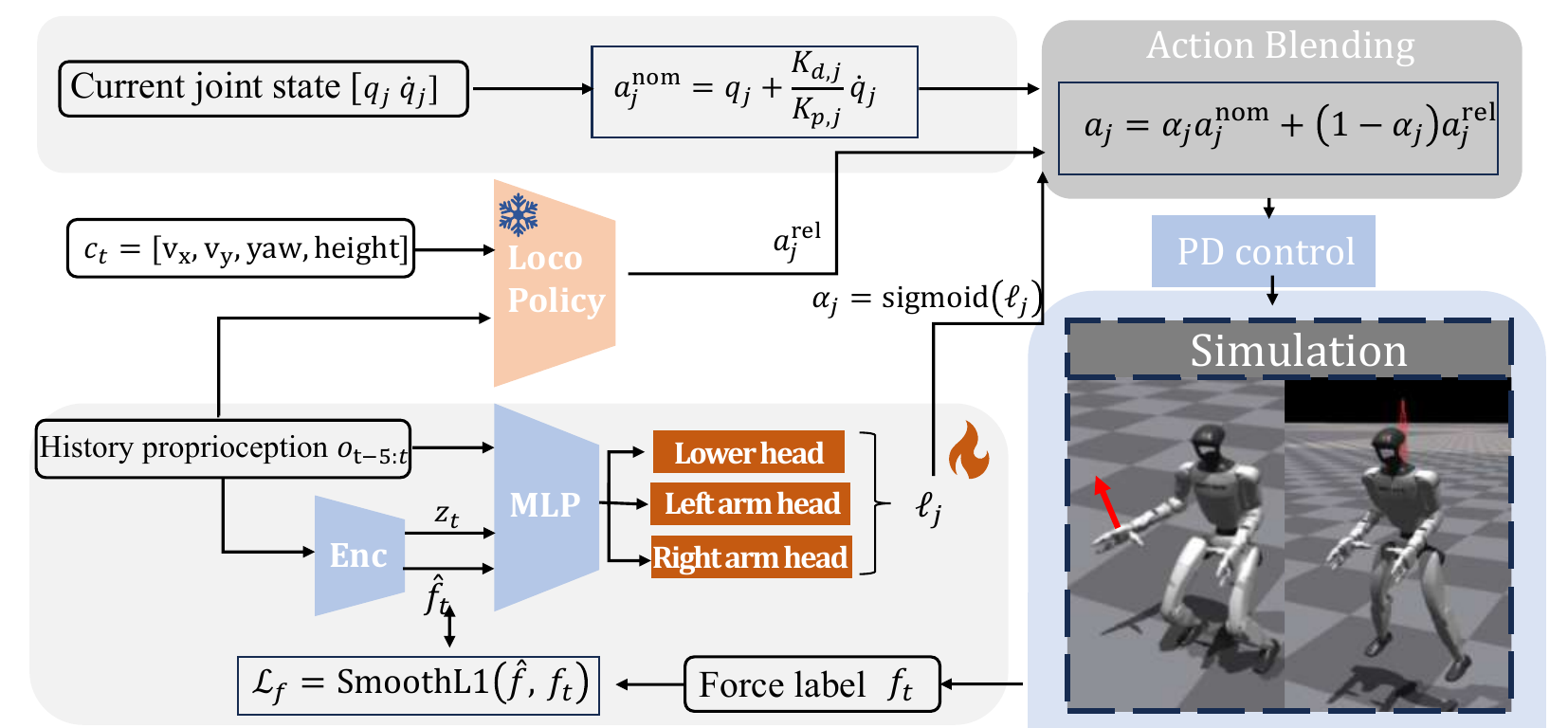}
\caption{ReflexShield overview. Joint state defines the relaxed target. The
frozen locomotion policy maps commands and proprioceptive history to nominal
actions. A history estimator predicts interaction forces. The ReflexShield
actor combines force estimates with current state to produce per-joint
blending coefficients. Privileged force labels and the critic network are
available only during training and are not used at deployment.}
\label{fig:overview}
\end{figure}

\section{Methodology}
\subsection{Architecture and inputs}
We use the 29-DoF Unitree G1 model \cite{li2025amo} with a frozen history-based
locomotion policy and a separate safety policy. The locomotion policy receives commands, inertial
measurements, joint positions and velocities, and previous actions. The safety
policy uses the same proprioceptive history, augmented with nominal targets and
full-body action history; the locomotion policy is not fine-tuned.

In simulation, the environment provides privileged labels for one torso-force
channel and two three-dimensional hand-force channels. A history estimator maps
the six-step proprioceptive history to a seven-dimensional predicted force
signal and a 32-dimensional dynamic latent. The estimator is trained against
the privileged force labels with Smooth L1 loss and the configured estimator
swap objective. During training, the actor input is gradually changed from the
privileged signal to the predicted signal over the first 600 iterations. At
deployment, only the predicted signal is available.

The ReflexShield actor concatenates the current proprioceptive observation, the
force signal, and the dynamic latent. Its shared MLP has three output heads:
15 lower-body/waist coefficients, 7 left-arm coefficients, and 7 right-arm
coefficients. The critic receives privileged observations and is used only by
PPO during training.

\subsection{Relaxed targets and action blending}
For each joint, the relaxed target is the position that cancels the nominal PD
torque at the current state, followed by action-scale conversion and clipping:
\begin{equation}
\begin{aligned}
q_j^{\rm rel} &= q_j+\frac{K_{d,j}}{K_{p,j}}\dot q_j,\\
a_j^{\rm rel} &=
\operatorname{clip}\!\left(\frac{q_j^{\rm rel}-q_j^0}{s_a}\right).
\end{aligned}
\label{eq:relax}
\end{equation}
The actor output is converted to an action-authority coefficient and blends the frozen
nominal action with this relaxed target:
\begin{equation}
\begin{aligned}
\alpha_j &= \sigma(z_j),\\
a_j &= \alpha_j a_j^{\rm nom}
 +(1-\alpha_j)a_j^{\rm rel}.
\end{aligned}
\label{eq:blend}
\end{equation}
Thus $\alpha_j=1$ preserves the nominal action and $\alpha_j=0$ selects the
relaxed branch. The coefficient lies in $[0,1]$, with larger values indicating
greater retention of nominal action authority. For numerical implementation,
values below $0.01$ and above $0.99$ are clipped to 0 and 1, respectively. The
waist is kept nominal, and lower-body blending is bypassed when a nonzero
locomotion command is present; suspension tests therefore use zero commands.

\subsection{Force-conditioned objectives}
The torso channel is trained to reduce lower-body action authority during
loading and restore it after unloading. For each active hand, the endpoint
force is mapped to joint torques using the transpose of the corresponding
Jacobian, and the target action authority is
\begin{equation}
\begin{aligned}
\tau_j^{\rm ext}&=(J_j^{\rm lin})^{\top}f,\\
\alpha_j^\star
&=\alpha_{\min}+(1-\alpha_{\min})\\
&\quad{}\times\left[1-\operatorname{LPF}\!\left(
c_{\rm arm}S\!\left(
\frac{|\tau_j^{\rm ext}|}{\tau_{\rm ref}}\right)
\right)\right].
\end{aligned}
\label{eq:force-conditioned-target}
\end{equation}
Here $S(\cdot)$ is the deadbanded smoothstep used in training and
$c_{\rm arm}$ is the commanded compliance level. Left and right channels are
processed independently; inactive groups use $\alpha_j^\star=1$. The arm
target loss used by the environment is
\begin{equation}
\mathcal{L}_{\rm arm}
 =\frac{1}{\max(1,\|{\bf M}\|_1)}
   \left\|{\bf M}\odot
   (\hat{\boldsymbol{\alpha}}-\boldsymbol{\alpha}^{\star})\right\|_2^2
\label{eq:force-conditioned-losses}
\end{equation}
where ${\bf M}$ masks active arm joints. The arm reward applies
$\exp[-\min(6,w_\alpha\mathcal{L}_{\rm arm})]$. The suspension reward
compares the action with
${\bf a}^{\star}(\rho)=(1-\rho){\bf a}^{\rm nom}+\rho{\bf a}^{\rm rel}$
and adds a pull-weighted torque cost inside $\exp[-\min(3,\cdot)]$. The
force estimator is trained with Smooth L1 loss and the configured
estimator-swap objective. Thus the command scales target softness rather than
Cartesian stiffness.

\subsection{Training and deployment}
Only the safety policy is optimized with PPO. The base locomotion checkpoint is
frozen. Arm action-authority targets provide an auxiliary masked regression loss during
early training, while the suspension and recovery objectives are applied by the
force-conditioned environment. Torso, left-arm, and right-arm episodes are
sampled separately with probabilities $0.30$, $0.35$, and $0.35$; force profiles,
magnitudes, and durations are randomized.

At deployment on an RTX 4060 laptop connected to the robot via Ethernet, 
the base and safety checkpoints are loaded together; 
the base policy produces the nominal action, the safety policy produces the action-authority coefficients, 
and their blend is computed at 50 Hz from robot-state feedback and sent to the robot.

\begin{figure}[t]
\centering
\includegraphics[width=\columnwidth]{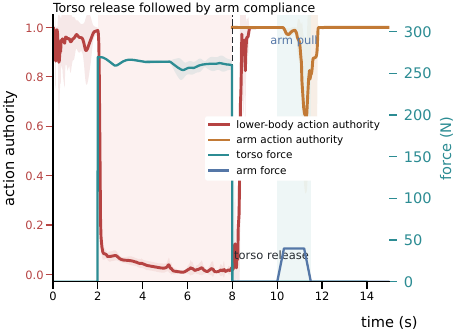}
\vspace{-0.6cm}
\caption{Recorded ReflexShield compliance sequence. Torso force and lower-body
action authority are shown first, followed after torso release by left-arm force
and arm action authority from a matched arm trial. Shading denotes the active intervals;
the dashed line marks torso release.}
\label{fig:results}
\end{figure}

\begin{table*}[t]
\caption{Matched simulation ablations. Torso tests use $\rho=0.5$; arm tests
use $c=0.25$. Entries are mean $\pm$ s.d. The last column is the ratio of
opposite-arm action authority under left- and right-hand perturbations.}
\label{tab:results}
\centering
\scriptsize
\setlength{\tabcolsep}{2.2pt}
\renewcommand{\arraystretch}{1.02}
\begin{tabular}{@{}lccc|ccc@{}}
\toprule
\multirow{2}{*}{Variant} & \multicolumn{3}{c|}{Torso perturbation ($\rho=0.5$)} &
\multicolumn{3}{c}{Arm perturbation ($c=0.25$)} \\
\cmidrule(lr){2-4}\cmidrule(l){5-7}
 & $\bar{\alpha}_{\mathrm{leg}}$ & \shortstack{Torque RMS\\(N\,m)} & \shortstack{$T_{\mathrm{rec}}$\\(s)} &
\shortstack{hit $\bar{\alpha}$\\left} & \shortstack{hit $\bar{\alpha}$\\right} &
\shortstack{opposite $\bar{\alpha}$\\left/right} \\
\midrule
ReflexShield & $0.253\pm0.042$ & $2.489\pm0.347$ & $0.095\pm0.114$ &
$0.907\pm0.077$ & $0.720\pm0.233$ & $1.000\pm0.000$ \\
w/o Force-signal & $0.844\pm0.050$ & $5.324\pm0.644$ & $0.160\pm0.228$ &
$1.000\pm0.000$ & $0.998\pm0.004$ & $1.001\pm0.002$ \\
Unified-output-head & $0.323\pm0.070$ & $2.824\pm0.839$ & $0.315\pm0.265$ &
$0.989\pm0.010$ & $0.761\pm0.179$ & $1.000\pm0.000$ \\
w/o suspension reward & $0.516\pm0.061$ & $4.347\pm0.878$ & $1.357\pm0.707$ &
$0.983\pm0.012$ & $0.886\pm0.176$ & $1.000\pm0.000$ \\
w/o arm reward & $1.000\pm0.000$ & $4.427\pm0.816$ & -- &
$0.409\pm0.032$ & $0.586\pm0.036$ & $1.894\pm0.093$ \\
\bottomrule
\end{tabular}
\end{table*}

\begin{table}[t]
\caption{Qualitative scope comparison. The entries summarize deployment
requirements and control scope.}
\label{tab:comparison}
\centering
\scriptsize
\setlength{\tabcolsep}{1.2pt}
\renewcommand{\arraystretch}{1.04}
\resizebox{\columnwidth}{!}{%
\begin{tabular}{@{}lccc@{}}
\toprule
Method & \shortstack{Nominal policy\\frozen} &
\shortstack{Additional training or\\interaction model} &
\shortstack{Compliance\\scope} \\
\midrule
Nominal & Yes & None & Nominal control only \\
ReflexShield & Yes & Force estimator and safety-layer PPO &
Suspension and unilateral arms \\
SoftMimic & No & Offline IK-compliant trajectories and policy learning &
Compliant whole-body motion \\
HAFO & No & Force-adaptive policy and explicit interaction model &
Suspension and upper-body interaction \\
\bottomrule
\end{tabular}
}
\end{table}

\begin{figure*}[t]
\centering
\includegraphics[width=0.90\textwidth]{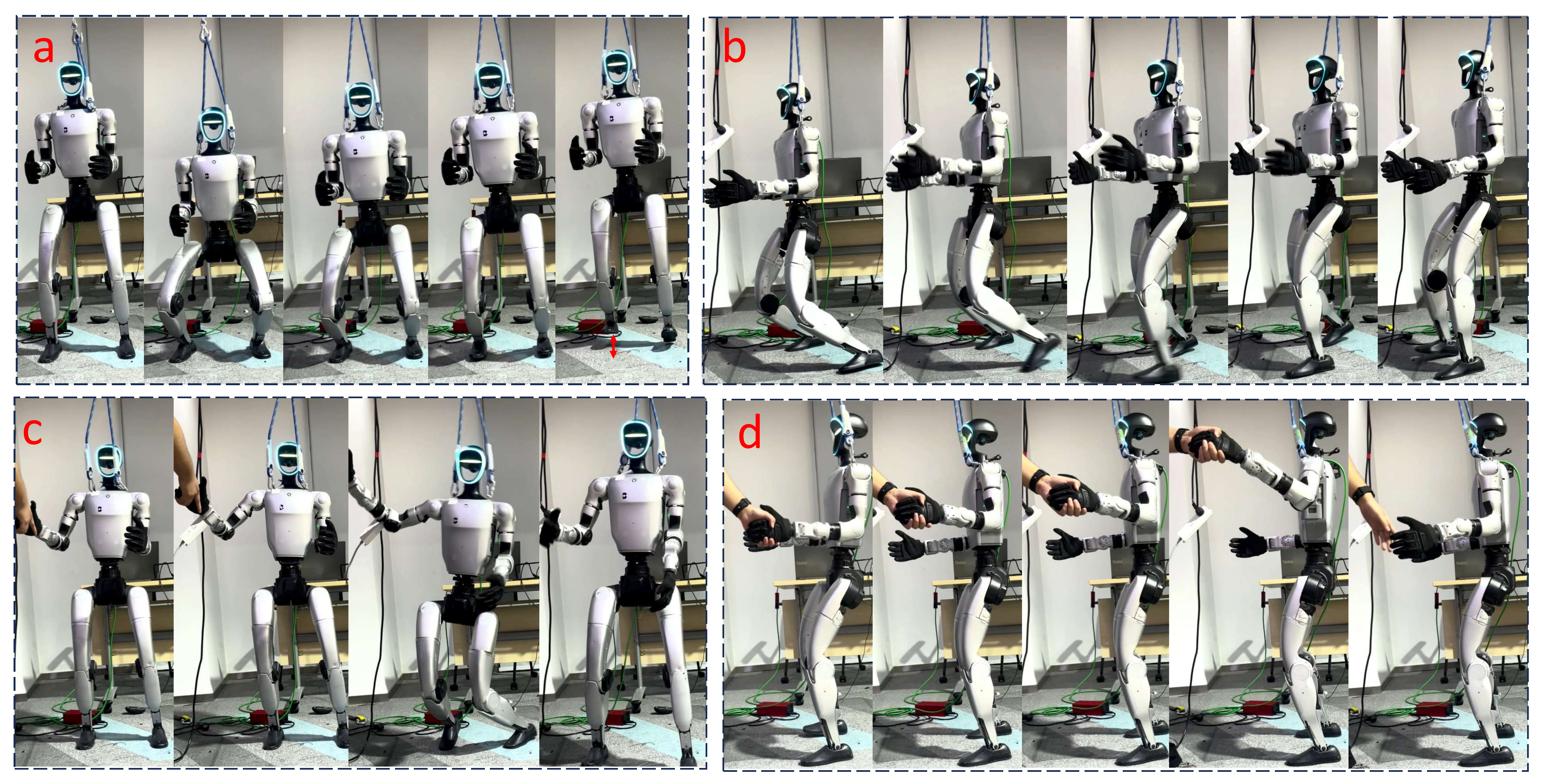}
\caption{Real-robot deployment demonstrations. (a) The low-level policy
commands a squat, after which the robot is lifted by a tether and the legs
relax. (b) Recovery to a standing posture after the tether is lowered.
(c) Right-hand pulling. (d) Left-hand pulling.}
\label{fig:hardware}
\end{figure*}

\section{Experiments}
\subsection{Metrics}
Simulation tests assess the response to torso loading and unilateral
hand-force perturbations. The lower-body action-authority coefficient
$\bar{\alpha}_{\mathrm{leg}}$ measures retention of nominal action authority,
whereas lower values indicate greater yielding. Leg torque RMS measures the
associated control effort. Parallel displacement measures yielding along the
applied force, and force--motion cosine measures directional alignment. We use
\begin{equation}
\begin{aligned}
\bar{\alpha}_{\mathrm{leg}}
\!&=\frac{1}{|\mathcal{L}|}\sum_{j\in\mathcal{L}}\alpha_j,
\qquad
\Delta x_{\parallel}
 \!&=\frac{\Delta{\bf x}^{\mathsf T}{\bf f}}{\|{\bf f}\|},\\
\cos\theta_f
 \!&=\frac{\Delta{\bf x}^{\mathsf T}{\bf f}}
 {\|\Delta{\bf x}\|\,\|{\bf f}\|}.
\end{aligned}
\label{eq:metrics}
\end{equation}
Here $\alpha_j\in[0,1]$ and $\cos\theta_f\in[-1,1]$. Values are averaged over
the active interval and reported as mean $\pm$ s.d. across matched runs.
Recovery time $T_{\mathrm{rec}}$ is the first post-release time at which
lower-body action authority exceeds $0.95$ for five consecutive control steps;
arm isolation is the opposite-arm action authority in a one-hand trial.

\subsection{Torso and arm compliance}
During the 6-s torso-loading trial, force-active lower-body action authority
fell from $0.968\pm0.050$ before loading to $0.027\pm0.008$ during loading.
The force label averaged $261.7\pm0.6$ N, and action authority returned above
$0.95$ after $0.42\pm0.08$ s from release.

Under separate 40 N, 1.5-s unilateral hand-force perturbations, endpoint displacement increased with
commanded compliance. At $c=0.05,0.25,0.50$, left-hand displacement was
$0.416\pm0.122$, $0.454\pm0.171$, and $0.731\pm0.213$ m; the corresponding
right-hand values were $0.401\pm0.180$, $0.547\pm0.212$, and $0.722\pm0.131$ m.
At $c=0.25$, force--motion cosine was $0.80\pm0.07$ for the left hand and
$0.72\pm0.13$ for the right hand. These results show that the safety policy 
suppressed lower-body authority during torso loading and rapidly restored it after release, 
while higher arm compliance increased endpoint displacement without substantially reducing force-motion alignment.

\subsection{Ablation and scope comparison}
Table~\ref{tab:results} evaluates four trained components under matched
perturbations.

\textbf{Force-signal ablation.} Masking the seven-dimensional force signal
during training increased lower-body action authority from
$0.253\pm0.042$ to $0.844\pm0.050$ and torque RMS from
$2.489\pm0.347$ to $5.324\pm0.644$~N\,m. In the arm trials, force--motion
cosine decreased from $0.789\pm0.082$ to $0.702\pm0.175$ for the left arm and
from $0.756\pm0.090$ to $0.483\pm0.266$ for the right arm. Together, these
changes indicate that force conditioning improves both torso softening and
arm force--motion alignment under the tested perturbations.

\textbf{Unified-head ablation.} Replacing the three body-part-specific heads
with a single 29-dimensional head increased recovery time from
$0.095\pm0.114$ to $0.315\pm0.265$~s and reduced left-arm force--motion cosine
from $0.789\pm0.082$ to $0.642\pm0.278$. These results are consistent with a
role for local output heads in reducing competition between lower-body and arm
objectives.

\textbf{Suspension-reward ablation.} Removing the suspension-compliance reward
increased lower-body action authority to $0.516\pm0.061$, torque RMS to
$4.347\pm0.878$~N\,m, and recovery time to $1.357\pm0.707$~s. Thus, the
remaining vertical action-authority objective alone was insufficient to
produce the desired suspension behavior.

\textbf{Arm-reward ablation.} Removing the arm reward reduced loaded-arm action
authority to $0.409\pm0.032$ and $0.586\pm0.036$ for left and right
perturbations, respectively, and opposite-arm action authority to
$0.646\pm0.020$ and $0.341\pm0.013$. Right-arm force--motion cosine also
decreased to $0.560\pm0.295$. Because the estimator and auxiliary arm pathway
remained active, these results indicate that the arm-compliance reward
contributes to both loaded-arm response and unloaded-arm isolation.

Table~\ref{tab:comparison} contrasts deployment requirements and control scope.
SoftMimic uses offline IK-compliant trajectories, whereas HAFO trains a
force-adaptive policy with an explicit interaction model
\cite{li2025softmimic,dong2025hafo}; both modify the nominal policy or its
motion-generation stack. ReflexShield keeps the locomotion policy frozen and
uses a proprioceptive force estimator to change action authority only when
interaction is detected. It requires neither compliant demonstrations nor
task-policy redesign, while its independent torso and arm pathways support
suspension softening, unilateral yielding, and recovery to the nominal branch.

\subsection{Real-robot deployment}
Figure~\ref{fig:hardware} shows ReflexShield on G1 hardware. During tether
lifting, the legs relaxed and returned toward standing after release in
(a,b). In (c,d), the loaded arm yielded along the pull while the opposite arm
retained its posture.. Under the strong pull in (c), the lower body exhibited a
slight backward lean that counteracted the applied force and helped maintain balance, 
suggesting that the policy learned a response beyond simple compliance softening.
These demonstrations qualitatively showed suspension softening, recovery, and directional arm yielding.

\vspace*{0.18in}
\section{Conclusion}
ReflexShield adds force-conditioned compliance to a frozen locomotion policy
through per-joint blending. In the tested scenarios, simulation and hardware
experiments showed lower-body softening, post-release recovery, and arm
displacement that increased with commanded compliance.

\clearpage
\small
\renewcommand{\refname}{References}
\bibliographystyle{IEEEbib}
\bibliography{refscopy}
\end{document}